\ifdefined\XeTeXversion\else\pdfoutput=1\fi
\documentclass[10pt]{article}
\usepackage[preprint]{tmlr}

\usepackage{amsmath,amsfonts,bm}

\def\eqref#1{equation~\ref{#1}}

\def\1{\bm{1}}

\DeclareMathAlphabet{\mathsfit}{\encodingdefault}{\sfdefault}{m}{sl}
\SetMathAlphabet{\mathsfit}{bold}{\encodingdefault}{\sfdefault}{bx}{n}

\newcommand{\E}{\mathbb{E}}

\newcommand{\R}{\mathbb{R}}

\usepackage{amsmath,amssymb,amsthm}
\usepackage{hyperref}
\hypersetup{pdftitle={Sketched Influence Is Damped Influence Plus Sketch Noise: What Averaging Projections Can and Cannot Fix}, pdfauthor={Agastya Seth, Sehej Jain, Yash Tomar}}
\usepackage{url}
\usepackage[capitalise,noabbrev]{cleveref}
\usepackage{booktabs}
\usepackage{graphicx}
\usepackage{xcolor}
\usepackage{adjustbox}
\usepackage{pgfplots}
\pgfplotsset{compat=1.18}

\newtheorem{proposition}{Proposition}
\newtheorem{observation}{Observation}
\crefname{observation}{Observation}{Observations}

\theoremstyle{remark}

\theoremstyle{definition}

\newcommand{\IF}{\mathrm{IF}}
\newcommand{\deff}[1][]{d_{\mathrm{eff}\ifx\relax#1\relax\else,#1\fi}}
\DeclareMathOperator{\trace}{tr}
\DeclareMathOperator{\rank}{rank}

\title{Sketched Influence Is Damped Influence Plus Sketch Noise:\\
What Averaging Projections Can and Cannot Fix}

\author{\name Agastya Seth \\ \addr Independent Researcher \AND \name Sehej Jain \\ \addr Independent Researcher \AND \name Yash Tomar \\ \addr Independent Researcher}

\begin{document}

\maketitle

\begin{abstract}
Training-data attribution methods such as TRAK, LoGra and TrackStar compress per-example gradients with a
random projection before they invert a curvature matrix. We measure what the projection does to influence
scores, separating a damping shift from sketch noise, and test how far averaging independent projections of
one model recovers. First, the projection supplies damping. Under a $64\times64$ Kronecker projection at
LoGra's sizes and ridge, the measured trace $\rho$, the effective dimension of the projected curvature per
sketch coordinate, has median 0.589--0.799 over modules on Pythia-14M to 160M. Under
the dense damping law this would mean the projection supplies most of the effective damping. Two-sided sketches
do not follow that law. For Kronecker-product curvature they factorise exactly at zero ridge; at a positive
ridge on such curvature they are only approximately a Kronecker-sum damping; and scalar readings of their
damping disagree. We therefore report the measured trace rather than an implied scalar. Second, the sketch
noise has a closed-form aggregate. At zero ridge, with the training-gradient Gram as curvature and a dense
i.i.d.\ sketch, the mean squared error of one sketch's scores over the training set, measured against influence
at the law's damping~$\mu$, differs from $\mu\|(F+\mu I)^{-1}g_q\|^2$ by a quantity that vanishes under the
hypotheses of LeJeune et al.'s first-order sketching theorem. It is an aggregate, not a per-pair variance.
Third, when the sketched score has a finite mean, averaging sketches of one model converges to it; for dense
sketches, given control of expectations that the cited theorem does not itself supply, that mean is influence
at~$\mu$ to first order, not at the nominal ridge. On held-out retraining targets for six CPU testbeds
and a FashionMNIST CNN, and against exact influence on Pythia-14M, averaging raises fidelity and LDS. Where the
law's extra damping costs LDS, the average trails exact influence at the nominal ridge. A forecast of the gain
from the sketches alone, built on an attenuation factor from prior work, is calibrated on the six CPU testbeds and on Pythia-14M's split-half comparison, but
misses its pre-registered tolerance on the CNN, the one convolutional network with retrained targets; there the
supported claim is only that averaging helps.
\end{abstract}
\section{Introduction}
\label{sec:intro}

Influence-based training-data attribution scores a training example $i$ for a query $q$ through a bilinear
form $g_q^\top (F+\lambda I)^{-1} g_i$ in per-example gradients, with $F$ a curvature matrix and $\lambda$ a
ridge. At the scale of language models neither the gradients nor $F$ fit in memory, so practical methods first
compress the gradients with a random projection $P$ and invert the projected curvature $P^\top F P$. TRAK
\citep{park2023trak} projects with a dense random matrix, LoGra \citep{choe2024logra} with a per-layer
Kronecker product of two small random matrices, and TrackStar \citep{chang2024trackstar} with a two-sided
Gaussian projection per block of layers and no ridge term. The projection is usually treated as a cost-saving
device whose effect is to add noise.

It does more than that. Random-matrix results for sketched inverses
\citep{lejeune2024sketched,patil2024free,derezinski2020precise} imply that, to first order, a dense sketch
replaces $(F+\lambda I)^{-1}$ by $(F+\mu I)^{-1}$ with an effective damping $\mu=\mu(k,\lambda)>\lambda$
fixed by $k$ and the spectrum of~$F$. A sketched influence score therefore differs from exact influence at the
nominal ridge in two ways: a \emph{damping shift} from $\lambda$ to $\mu$, which is systematic, and
\emph{sketch noise} around influence at~$\mu$, which averages out over independent sketches when the score
has finite moments. This paper
measures both on real models, states what is exact, what is asymptotic and what is empirical, and tests what
averaging sketches of one model buys on held-out targets.

\paragraph{Contributions.}
\begin{enumerate}
\item \textbf{The measured trace} (\cref{sec:damping}). For a $64\times64$ Kronecker projection at LoGra's sizes
and ridge we measure $\rho=\trace[C(C+\lambda I)^{-1}]/k$, where $C=P^\top FP$: the effective dimension of the
projected curvature per sketch coordinate. The median over modules is 0.589 on Pythia-14M and
0.698 on Pythia-70M at $8{,}192$ sequences, rising to 0.799 on Pythia-160M at
$32{,}768$. This trace is a model-free measurement; only under the dense law's mapping is it the share of the
effective damping that the projection supplies. Two-sided
sketches do not follow the dense law. For Kronecker-product curvature, at zero ridge they factorise exactly into
two one-sided sketches; at LoGra's ridge on such curvature they are close to, but in general not in, a Kronecker-sum
damping family. On real layers, scalar readings of ``the'' damping disagree with one another by more than a
factor of two. We therefore report the measured trace, not an implied scalar.
\item \textbf{An aggregate noise law} (\cref{sec:noise}). At zero ridge, with $F$ the Gram matrix of the $N$
training gradients, the mean squared error of one sketch's scores over all $N$ training examples, measured
against influence at~$\mu$, is linear in the sketched inverse because of the exact identity $HFH=H$. Under the
hypotheses of LeJeune et al.'s first-order theorem it converges additively to $\mu\|(F+\mu I)^{-1}g_q\|^2$
for a query gradient~$g_q$. This is a statement about the aggregate over the training set, not a variance for
one query--candidate pair: high-overlap pairs carry about twice the per-pair form.
\item \textbf{Held-out evidence for averaging} (\cref{sec:averaging}). When the sketched score has a finite mean,
averaging independent sketches of one model converges to it; we give the moment conditions and an example
without a mean. For dense sketches, given control of expectations (for example, gradients in the range
of~$F$), that mean is influence at~$\mu$ to first order, not at~$\lambda$. On six CPU testbeds with $100$ retrained models each, 24 sketches raise held-out LDS by
0.04--0.37 over one sketch and reach 91.8--99.7\% of
the LDS of a dense-law reference, exact influence at~$\mu$ evaluated at the fitted mean ridge. In all
36 cells at LoGra's ridge, the 24-average lands on the same side of exact influence at the
nominal ridge as that reference does: above it in
16 cells, and below it in the rest, where the law's extra damping costs LDS. On a FashionMNIST
CNN, with readings registered before the run, averaging helps at both sketch sizes. On Pythia-14M's MLP layers, averaging
eight sketches raises Spearman correlation with exact influence from 0.654 to 0.907.
\end{enumerate}

\paragraph{What we do not claim.} A forecast of averaging's gain from the sketches alone (\cref{sec:forecast})
uses an attenuation factor whose larger-to-smaller ratio is the multiplier of \citet[Eq.~(10)]{vary2026causal},
without their retraining anchor. It is an empirical forecast, not a bound: in a two-dimensional example every draw is perfectly correlated with
exact influence while the forecast reads $0.71$ (\cref{app:forecast}). It is calibrated on the six CPU testbeds and
on Pythia-14M's split-half comparison, and it misses its registered tolerance on the CNN, the one convolutional
network with retrained targets, where it overstates the gain from averaging. On the CNN we claim only that
averaging helps. For Kronecker-product curvature, the averaged
Kronecker sketch is in general not in the Kronecker-sum family, even up to scale (\cref{app:kron}). The noise law gives no variance for a single score.
Our scope is raw bilinear scores (and LoGra's self-influence normalisation where stated) against a stated
exact reference: the Gauss--Newton matrix on the CPU testbeds and the block-diagonal empirical-gradient Gram on
the language models. Retraining-based claims are made only where retrained targets exist.
\section{Setting and notation}
\label{sec:setting}

\paragraph{Scores.} Let $g_q$ be the gradient of a query's loss (or margin) and $g_i$ that of a training example's loss. With a
symmetric positive semi-definite curvature $F\in\R^{d\times d}$ and ridge $\lambda\ge0$, the score
$\tau_\lambda(q,i)=-g_q^\top(F+\lambda I)^{-1}g_i$ is a curvature-based influence approximation. With $F$ the
Hessian of the training objective at a suitable stationary solution and $\lambda=0$, it is the derivative of the
query's loss as example $i$ is up-weighted \citep{koh2017influence}; with a Gauss--Newton matrix or a gradient
Gram as~$F$, or a ridge, it approximates that derivative. \emph{Exact influence} means this score computed
without a sketch for the stated $F$ and~$\lambda$. A sketch $P\in\R^{d\times k}$, normalised so that $\E[PP^\top]=I$,
gives the sketched score
\begin{equation}
\hat\tau_P(q,i)=-g_q^\top H g_i,\qquad H=P\,(P^\top FP+\lambda I)^{+}P^\top .
\label{eq:sketched}
\end{equation}
At $\lambda=0$, $H=P(P^\top FP)^{+}P^\top$ is invariant to rescaling~$P$. In the theory the superscript $+$ is
the exact Moore--Penrose inverse. In zero-ridge computations it is the symmetric spectral pseudo-inverse with
a relative eigenvalue cutoff, given for each study in \cref{app:rank} (at a positive ridge $C+\lambda I$ is
solved directly), which also shows that a fixed cutoff can break
\cref{prop:noise}(ii). LogIX, LoGra's library, scores
$+g_q^\top Hg_i$. Correlations are unaffected by the sign, but the two tails swap, and we label tails in LogIX's
convention.

\paragraph{Sketches.} \emph{Gaussian}: i.i.d.\ $\mathcal N(0,1/k)$ entries. \emph{SJLT-$s$}: $s$ nonzeros of
$\pm1/\sqrt s$ per row, in distinct columns. \emph{Kronecker}: for a linear layer with input and output
dimensions $d_i,d_o$, $P=P_o\otimes P_i$ with $P_o\in\R^{d_o\times k_o}$ and $P_i\in\R^{d_i\times k_i}$ drawn
independently, so $k=k_ok_i$. LoGra applies one per linear layer, and TrackStar one per block of layers. We use
LoGra's sizes $k_i=k_o=64$ and its relative ridge $\lambda=0.1\times$ the mean eigenvalue of $C=P^\top FP$, which
we call LoGra's rule, with Gaussian factors; LogIX draws its factor entries from a uniform distribution.

\paragraph{The damping law.} Let $\deff[F](\mu)=\trace[F(F+\mu I)^{-1}]$. For a dense i.i.d.\ sketch, LeJeune
et al.'s Theorem~4.1 \citep{lejeune2024sketched} gives, to first order,
$P(P^\top FP+\lambda I)^{-1}P^\top\simeq(F+\mu I)^{-1}$, with $\mu=\mu(k,\lambda)$ the solution of
\begin{equation}
\lambda=\mu\Bigl(1-\frac{\deff[F](\mu)}{k}\Bigr).
\label{eq:law}
\end{equation}
At $\lambda=0$ this is $\deff[F](\mu)=k$ \citep{derezinski2020precise}. We write $R=(F+\mu I)^{-1}$ and
$\IF(\mu)$ for exact influence at damping~$\mu$. For sketches that are asymptotically free from~$F$,
\citet[Thm.~1]{patil2024free} give the same equivalence with $\mu=\lambda\,\mathcal S_\nu(-k\rho/d)$, where
$\mathcal S_\nu$ is the S-transform of the spectral distribution $\nu$ of $PP^\top$ and $\rho$ is defined
next. We call this the \emph{free reading}. For i.i.d.\ sketches it reduces to $\lambda/(1-\rho)$. A Kronecker
sketch is free from a curvature with generic eigenvectors, but not from curvature aligned with its factors, so
for real layers the free reading is a model, not a theorem.

\paragraph{The measured trace.} For one draw, $\rho=\trace[C(C+\lambda I)^{-1}]/k=\deff[C](\lambda)/k$, the
effective dimension of the projected curvature per sketch coordinate. It is computed from the projected matrix
alone, and $k\rho=\trace[FH]$ exactly. Under the dense law $\rho\approx\deff[F](\mu)/k$, so
by~\eqref{eq:law} $\mu/\lambda\approx1/(1-\rho)$ and $(\mu-\lambda)/\mu\approx\rho$. Only under this mapping is
$\rho$ the share of the effective damping that the projection supplies. With $F=I$,
$\lambda=0.1$ and any orthogonal square~$P$, $\rho=10/11$ although $P(P^\top FP+\lambda I)^{-1}P^\top=(F+\lambda
I)^{-1}$: the projection shifts nothing, yet the mapping reads $\mu=11\lambda$. The
trace itself is the model-free
measurement; for two-sided sketches the mapping is a prediction, not a measurement (\cref{sec:twosided}).

\paragraph{References and metrics.} On the CPU testbeds $F$ is the Gauss--Newton matrix and targets come from
retraining. On the language models $F$ is the block-diagonal (per-module) Gram of per-sequence gradients, and
the reference is exact influence with that~$F$ at each module's free reading of~$\mu$ (or at~$\lambda$, where
stated). On the CNN we use TRAK's estimator \citep{park2023trak}: gradients of the correct-class margin
$\log[p_y/(1-p_y)]$ for queries and training examples alike, $F$ the Gram of the training margin gradients (so $C$ is that of the sketched ones),
and TRAK's weighting by $1-p_i$. \emph{LDS} is the mean over queries of the Spearman correlation, across
retrained subset models, between predicted and actual changes in the query's margin (CPU testbeds and CNN)
\citep{park2023trak}. \emph{Fidelity} is the mean over queries of the Spearman correlation between sketched and
exact scores. \emph{Top-10 overlap} is the mean over queries of the fraction of the 10 highest (or lowest)
candidates that the two scores share. An $m$-average averages the scores of $m$ independent sketches of one model. A design, reading or threshold that we call \emph{registered} was fixed before its run; none was filed in a public registry.
\section{What the projection does to the curvature}
\label{sec:damping}

\subsection{Dense sketches follow the damping law}
\label{sec:dense}

The law~\eqref{eq:law} is known; we checked that it transfers to attribution on real gradients. On Pythia-14M
layers, we averaged 16 Gaussian, SJLT-4 or CountSketch sketches at LoGra's ridge, for $k$ up to twice the rank
of~$F$. In 63 of 64 cells the average behaves as exact influence at a scalar damping (ridge-likeness
of at least 0.95, \cref{app:setups}; thresholds fixed before the run). That damping is 0.91--1.15 times the law's
$\mu(k,\lambda)$. The exception is CountSketch at $k=64$ on the embedding, with ridge-likeness 0.94. For SJLT, the
trace $\rho$ read from one projected matrix differs from $\deff[F](\hat\mu)/k$ by less than 0.0034 in every draw, where
$\hat\mu$ solves~\eqref{eq:law} with $\rho$ in place of $\deff[F](\mu)/k$. One matrix's read-off is a
percent-level diagnostic, not an exact one: on the two digits testbeds, for $k\ge5\%$ of the rank, 90\% of
single Gaussian draws are within 4.1\% of the law at $\lambda=0$, but at $k=27$ on digits logistic regression
only 8 of 32 are within 1\%.

The law fails for coordinate masks, which are not a ridge below the rank. For dense-like sketches at
$\lambda=0$ it holds up to
$0.8\times$ the rank (31 of 32 cells). Near the rank the law's own noise swamps a 16-average: at $0.95\times$ the
rank the fitted damping on two of the three modules is 0.35--1.58 times the law's, and at $k$ equal to the rank
every cell with a dense-like sketch is unstable. Above the rank all cells agree with exact unregularised influence, but this is close to
an identity rather than a test: once the projected training gradients have the rank of~$F$ (here $N=2{,}048\le k$), $FHF=F$, so the
sketched scores of the in-span part of a query are exact \citep[see also][Thm.~1]{hu2026unified}.
In a registered comparison on two exact layers (\cref{app:setups}), the average of 8 sketches is
closer to the mean of exact influence at the draws' read-offs $\hat\mu_e$ than at their nominal ridges
$\lambda_e$ in 10 of 12 module and sketch pairs. That includes all
6 SJLT pairs: at $k=4{,}096$ the per-query Spearman correlation is 0.950
against 0.915 on the attention output, and 0.905 against
0.885 on the MLP down-projection. The two exceptions are the $16\times16$ and $32\times32$
Kronecker sketches on the MLP down-projection (0.543 against 0.559, and
0.686 against 0.689, a near tie). The damping best fitted to their averages,
$0.95$ and $1.50\times\lambda$, is below their read-offs (2.9 and
2.4$\times\lambda$), while the other four Kronecker pairs favour the read-offs. We do not
have intervals over the 64 queries for these differences. Where the read-offs are closer, the margin is 0.015--0.084.
The two targets are themselves close, with Spearman correlation 0.90--0.99.
The protocol's other registered outcome asks whether, for one draw, the shift from $\lambda_e$ to $\hat\mu_e$
changes the ranking materially, defined as a mean per-query Spearman correlation below 0.9 between the two exact
targets. Of the 96 draws, 0 did (minimum 0.900214). So the
read-off target can be preferred even though, by the registered threshold, the shift changes no draw's ranking
materially.

\subsection{Two-sided sketches do not give a scalar damping}
\label{sec:twosided}

For a Kronecker sketch the dense theorem does not apply: the entries of $P_o\otimes P_i$ are not independent.
When the curvature is itself a Kronecker product, as K-FAC assumes \citep{martens2015kfac}, the zero-ridge
sketch factorises exactly. This is a direct consequence of known results, which we have not found stated.

\begin{observation}[Zero-ridge factorisation]
\label{prop:kron}
Let $F=A\otimes B$ and $P=P_o\otimes P_i$, and let $^+$ denote the exact Moore--Penrose inverse. Then, for every
draw,
\[
P\,(P^\top FP)^{+}P^\top=\bigl[P_o(P_o^\top AP_o)^{+}P_o^\top\bigr]\otimes\bigl[P_i(P_i^\top BP_i)^{+}P_i^\top\bigr].
\]
With $P_o$ and $P_i$ independent, the expectation over draws is the Kronecker product of the two factor
expectations whenever both exist.
\end{observation}

The proof is one line (\cref{app:proofs}). \citet[Thms.~5--6]{hu2026unified} give an exactness condition and
factor-wise sketch sizes for Kronecker sketches of Kronecker curvature; the observation concerns the expectation
over sketches. The factor expectations exist when $A$ and $B$ are nonsingular, since then
$0\preceq P_o(P_o^\top AP_o)^+P_o^\top\preceq A^{-1}$, and likewise for~$B$; with a singular factor an entry
can lack a mean, as in the example of \cref{sec:averaging} (\cref{app:moments}). Each factor is a one-sided
sketch. Where the one-sided theorem's hypotheses hold for that factor, its average is to first order a shifted
inverse $(A+\alpha_0I)^{-1}$ with $\deff[A](\alpha_0)=k_o$, given the control of \cref{app:moments}; likewise
for~$B$. Each factor must qualify: if $k_o>\rank(A)$, no $\alpha_0\ge0$ exists, though the factorisation holds
(\cref{app:proofs}). Where both qualify, to that order the zero-ridge Kronecker sketch has the form of K-FAC's factored Tikhonov damping \citep[arXiv version, Sec.~6.3]{martens2015kfac}, which replaces
$(A\otimes B+\lambda I)^{-1}$ by a product of damped factors, with the factor dampings set by $k_o$ and $k_i$
rather than chosen.

At a positive ridge there is in general no factorisation; with one coordinate per side, LoGra's relative ridge
only rescales, and the average factorises (\cref{app:kron}). For $F=A\otimes B$ with diagonal factors, the
average is close to a Kronecker-sum precision $(A\otimes B+\alpha I\otimes B+\beta A\otimes I+\delta I)^{-1}$,
but in general it is not in that family, even up to scale: an analytic $3\times2$ example lies outside it
(\cref{app:kron}). A family member scaled by $\gamma$ has precision
$\gamma[(a_i+\alpha)(b_j+\beta)+\delta-\alpha\beta]$, so every rectangular difference
$p_{ij}-p_{ij'}-p_{i'j}+p_{i'j'}$ equals $\gamma(a_i-a_{i'})(b_j-b_{j'})$, with one $\gamma$ for all rectangles.
On a control with $n=32$ eigenvalues $a_j=b_j=1/j$ per factor, $8$ sketch coordinates per factor and
131,072 draws, the best unscaled member leaves a relative Frobenius error of 0.6\% in
the averaged weights on this spectrum (the best scalar ridge 18\%). Yet the ratio of the measured to the family's rectangular difference
varies across rectangles anchored at the first corner, from 1.047 to 1.069
(5--95\%, standard error about 0.001), so no single~$\gamma$ fits. For the full corner rectangle
the excess over the unscaled family is 7.1\% (s.e.\ 0.12 points). At the same
sketch-to-size ratio it is 2.3\% at $n=64$ and 0.6\% at $n=128$, under LoGra's
per-draw ridge, a fixed ridge and zero ridge alike (\cref{app:kron}). The family is therefore an approximation
that improves with dimension, not an exact description. Since rankings ignore a common scale, the
attribution-relevant part of the departure is the variation of the ratio, about 2\% at $n=32$. It measures
departure from a common scale; its effect on near-tied rankings would need score data, which this control does
not produce.

Either way, the average is not a ridge, so ``the damping'' of a two-sided sketch has no single value. We compare
five scalar readings, each in units of~$\lambda$: the \emph{dense read-off} $1/(1-\rho)$; the \emph{full-spectrum
law}, \eqref{eq:law} solved with $F$'s spectrum; the \emph{free reading}; the \emph{trace-matched} damping, which
solves $\deff[F](\mu)=k\rho$; and the \emph{pooled-Pearson} damping, the grid value whose exact influence best
matches the sketched scores in Pearson correlation pooled over query--candidate entries. On one layer-2 module
of Pythia-14M they range from $2.1$ to $4.9$. On Pythia-14M's 12 MLP modules, against the pooled-Pearson
damping of an 8-average, the free reading is within one 13\% grid step in
9 of 12 modules and the law in 9; their nearest misses
are 1.02 and 1.02 steps away. The trace-matched damping sits
1.2--3.7 steps above it and the dense read-off
1.3--4.9 steps below it in every module.

\subsection{The measured trace on Pythia}
\label{sec:trace}

\begin{table}[t]
\centering
\small
\caption{The measured trace $\rho=\trace[C(C+\lambda I)^{-1}]/k$ under a $64\times64$ Kronecker projection with
Gaussian factors at LoGra's ridge, Pythia models at sequence length 128, medians over modules. Only $\rho$ is
measured. The dense prediction $1/(1-\rho)$ and the free reading are model-based conversions to a scalar
damping in units of~$\lambda$, and they disagree for two-sided sketches. The zero-ridge statistic
$k/\trace C^{-1}$ (in units of~$\lambda$) is a descriptive harmonic mean. For a two-sided sketch it is not a
calibrated damping: with $F=I$ it reads $1$ where the scalar equivalent is~$3$.}
\label{tab:trace}
\begin{adjustbox}{max width=\linewidth}\begin{tabular}{lrrrrrrr}
\toprule
model & $N$ & modules & median $\rho$ & modules with $\rho \ge 0.5$ & $1/(1-\rho)$ & free reading & $k/\operatorname{tr}C^{-1}$ \\
 & & & (measured) & & (dense prediction) & (prediction) & (zero-ridge statistic) \\
\midrule
Pythia-14M & 8,192 & 24 & 0.589 & 17 & 2.43 & 3.94 & 0.35 \\
Pythia-70M & 8,192 & 24 & 0.698 & 21 & 3.32 & 3.71 & 1.49 \\
Pythia-70M & 32,768 & 24 & 0.767 & 21 & 4.29 & 4.85 & 2.87 \\
Pythia-160M & 8,192 & 48 & 0.728 & 39 & 3.67 & 4.07 & 1.83 \\
Pythia-160M & 32,768 & 48 & 0.799 & 41 & 4.98 & 5.57 & 3.53 \\
\bottomrule
\end{tabular}\end{adjustbox}
\end{table}

\Cref{tab:trace} reports $\rho$ for LoGra's configuration. It is the statistic that needs no model of the
sketch: $k\rho=\trace[FH]$ exactly, and it is unchanged by rescaling~$P$ when $\lambda$ follows LoGra's
relative rule. At $8{,}192$ sequences the median is 0.589, 0.698 and 0.728
on Pythia-14M, 70M and 160M, and at $32{,}768$ sequences it is 0.767 and 0.799; beyond
$8{,}843$ sequences the sample adds further chunks of the same documents (\cref{app:setups}). Read
through the dense law, this would mean that at LoGra's defaults the projection supplies most of the effective
damping, and a larger share as more sequences build~$F$. For two-sided sketches that reading is a model, not a
measurement; $\rho$ itself is. Across eight independent projections of each Pythia-14M module, the standard
deviation of $\rho$ has median 0.006 (maximum 0.016). LoGra's ridge itself varies by a
median 4.4\% across draws. These spreads cover projection randomness only. For sequence
sampling we have a post-hoc estimate on Pythia-70M (\cref{app:setups}). Over 20 random
partitions of its 8{,}192 sequences into disjoint halves and quarters, under the same projections, the median
$\rho$ has standard deviation 0.0043 at 4{,}096 sequences and 0.0021 at 2{,}048. The
spread did not fall as $1/\sqrt N$ between the two sizes, which was our condition, fixed in advance, for
extrapolating it, so we give no estimate at 8{,}192. A single sequence sets the size of the spread. Its
squared projected-gradient norm is up to 1{,}297 times the median, and it is the highest-norm sequence in
17 of 24 modules. In all 20 partitions the half that holds it
has the lower median $\rho$, by 0.0041--0.0089. It inflates $\trace C$, and with it
LoGra's ridge, relative to the bulk of the spectrum. With that shift removed, the spread is
0.0009 at 4{,}096 and 0.0006 at 2{,}048 (ratio 0.63), so the
scaling still fails, for a reason we have not identified. At 2{,}048 sequences, fewer than $k$, $\rho$ cannot
exceed $N/k=0.5$, which may contribute. Leaving the sequence out of all 8{,}192 moves the median $\rho$ from
0.6985 to 0.7002, and one layer-0 module by 0.019. Each model was
measured at one checkpoint, with one sample of sequences and one projection seed per module. The three models
also differ in depth and compression ratio as well as width, so the comparison across models is descriptive,
not a width effect.
\section{Sketch noise: an aggregate law}
\label{sec:noise}

Around influence at~$\mu$, a single sketch's scores are noisy. Over all Pythia-14M layers, one projection's
scores reach Spearman 0.76 against exact block-diagonal influence at each module's free reading
of~$\mu$, and an 8-average reaches 0.94. This section gives the size of that noise in aggregate, for
dense one-sided sketches.

\begin{proposition}[Aggregate squared error at zero ridge]
\label{prop:noise}
Let $G\in\R^{N\times d}$ hold the training gradients $g_1,\dots,g_N$ as rows, $F=G^\top G/N$, and $g_q\in\R^d$ a
query gradient. Let $P\in\R^{d\times k}$, $H=P(P^\top FP)^{+}P^\top$ with $^+$ the exact Moore--Penrose
inverse, $\mu$ the solution of
$\deff[F](\mu)=k$, and $R=(F+\mu I)^{-1}$.
\begin{enumerate}
\item[(i)] \emph{(Exact, every draw.)} The mean squared error over the training set is
\[
\frac1N\sum_{j=1}^N\bigl(g_q^\top Hg_j-g_q^\top Rg_j\bigr)^2=g_q^\top(H-R)F(H-R)g_q .
\]
Since $HFH=H$, this equals $g_q^\top Hg_q-2g_q^\top HFRg_q+g_q^\top RFRg_q$, which is linear in~$H$.
\item[(ii)] \emph{(Asymptotic.)} Suppose, along a sequence of problems:
$\|F\|$ is bounded and the smallest nonzero eigenvalue of $F$ is bounded away from~$0$;
the entries of $\sqrt k\,P$ are i.i.d.\ draws from one distribution, the same for every problem in the
sequence, with mean~$0$, variance~$1$ and finite $(8+\delta)$-th moment for some $\delta>0$, independent of $G$
and~$g_q$;
$0<\liminf k/d\le\limsup k/d<\infty$;
$\limsup k/d<\liminf \rank(F)/d$;
and $\|g_q\|$ is bounded. Then, almost surely,
\[
\frac1N\sum_{j=1}^N\bigl(g_q^\top Hg_j-g_q^\top Rg_j\bigr)^2-\mu\,\|Rg_q\|^2\;\longrightarrow\;0 .
\]
\end{enumerate}
\end{proposition}

\emph{Proof sketch} (\cref{app:proofs}). The first equality in~(i) is the definition of~$F$; the second uses
$C^+CC^+=C^+$ for $C=P^\top FP$. For part~(ii), the hypotheses are those of LeJeune et al.'s Theorem~4.1, with the entry law fixed along
the sequence, at zero
ridge \citep{lejeune2024sketched}. Its conclusion, applied with the trace-norm-bounded test matrices
$g_qg_q^\top$ and $FRg_qg_q^\top$, gives $g_q^\top Hg_q-g_q^\top Rg_q\to0$ and
$g_q^\top HFRg_q-g_q^\top RFRg_q\to0$. Substituting these into~(i) leaves
$g_q^\top R(I-FR)g_q=\mu\|Rg_q\|^2$, since $I-FR=\mu R$. \hfill$\square$

\paragraph{What the proposition does and does not say.} The convergence is additive. A relative statement would
need a lower bound on $\mu\|Rg_q\|^2$, which we do not assume. Part~(i) also holds for a pseudo-inverse with a
relative eigenvalue cutoff, but part~(ii) needs the exact inverse. In the example of \cref{app:rank}, a
full-rank $F$ with one eigenvalue $1$ and a bulk at $10^{-14}$, with $k=d/4$ and a query in the bulk, a
cutoff of $10^{-12}$ keeps only one direction at every size, and the aggregate tends to a third of
$\mu\|Rg_q\|^2$. The moment condition is on one law for the whole sequence, as for our Gaussian sketches; a moment
merely finite at each~$d$ admits unit-variance sketches that are almost surely zero for all large~$d$
(\cref{app:proofs}). The theorem covers dense i.i.d.\ sketches; for
SJLT and CountSketch, whose entries are not i.i.d., and for a curvature other than $G^\top G/N$ (the
Gauss--Newton matrices of our CPU testbeds), the comparisons below are empirical. The statement concerns the
mean over all $N$ training gradients; for a scored subset it holds only in expectation over a uniformly random
subset. It gives no variance for a single score. Writing the aggregate as a sum of per-pair terms
$\mu\|Rg_q\|^2\|Rg_j\|^2/\trace(FR^2)$ (they sum correctly, because $\frac1N\sum_j\|Rg_j\|^2=\trace(FR^2)$) does
not make each term a variance. Pairs whose $R$-overlap $c=(g_q^\top R^2g_j)^2/(\|Rg_q\|^2\|Rg_j\|^2)$ is large
carry about twice that term (up to $2.16$ times, in the self-pair bin for SJLT-4 on digits). A Wishart-type factor $(1+c)$ fits within 6\% for Gaussian sketches and for SJLT-4
on a synthetic~$F$, but not everywhere: for SJLT-4 at $0.6\times$ rank on digits, the bins with $c\ge0.01$ sit
4--21\% above it.

\paragraph{Checks.} \Cref{tab:noise} compares Monte Carlo squared error with $\mu\|Rg_q\|^2$ on a synthetic
$F=G^\top G/N$ ($d=400$, $N=300$, power-law population), with every one of the $N$ training gradients scored.
Averaged over 400 draws per query, the ratio is 1.003--1.017 (mean over
queries) for Gaussian and SJLT-4 sketches at three~$k$. Single draws spread widely: the central 90\% range over
draws and queries is about 0.74--1.37 (0.782--1.276
for Gaussian at $k=150$). On the six CPU testbeds (Gaussian, $\lambda=0$, 32 sketches, Gauss--Newton~$F$) the
Monte Carlo noise over the formula is 0.97--1.04.

\begin{table}[t]
\centering
\small
\caption{Monte Carlo squared error of one sketch's zero-ridge scores against $\IF(\mu)$, over the prediction
$\mu\|Rg_q\|^2$. Synthetic $F=G^\top G/N$: $d=400$, $N=300$ (rank 300), 400 draws, every training
gradient scored. ``Mean'' and ``range over queries'' first average each query's ratio over draws. ``Single
draws'' is the central 90\% range over individual draws and queries. ``All pairs'' pools every
query--candidate pair. Digits LR is an empirical check outside the proposition: $F$ is the Gauss--Newton matrix
($d=650$, rank 540), not the Gram of the scored gradients, with 50 queries, 300 scored candidates and 400 draws,
and ``all pairs'' compares the pooled Monte Carlo variance with the pooled per-pair terms. Every solve uses the
rank rule of \cref{app:rank}.}
\label{tab:noise}
\begin{adjustbox}{max width=\linewidth}\begin{tabular}{llrrrrr}
\toprule
$F$ & sketch & $k$ & mean over queries & range over queries & single draws (5--95\%) & all pairs \\
\midrule
synthetic & Gaussian & 75 & 1.003 & [0.983, 1.014] & [0.76, 1.30] & 1.003 \\
synthetic & SJLT-4 & 75 & 1.005 & [0.991, 1.018] & [0.76, 1.29] & 1.005 \\
synthetic & Gaussian & 150 & 1.007 & [0.990, 1.025] & [0.78, 1.28] & 1.007 \\
synthetic & SJLT-4 & 150 & 1.007 & [0.995, 1.025] & [0.78, 1.27] & 1.007 \\
synthetic & Gaussian & 225 & 1.017 & [0.992, 1.037] & [0.74, 1.37] & 1.017 \\
synthetic & SJLT-4 & 225 & 1.010 & [0.987, 1.028] & [0.74, 1.36] & 1.010 \\
digits LR & Gaussian & 108 & -- & -- & -- & 0.999 \\
digits LR & SJLT-4 & 108 & -- & -- & -- & 1.003 \\
digits LR & Gaussian & 324 & -- & -- & -- & 1.003 \\
digits LR & SJLT-4 & 324 & -- & -- & -- & 1.004 \\
\bottomrule
\end{tabular}\end{adjustbox}
\end{table}

\paragraph{A numerical point.} Part~(i) needs $HFH=H$ draw by draw, which a careless solve can break. Sparse
sketches give exactly singular projected matrices with positive probability: on digits with SJLT-4 at $k=324$,
16.5\% of draws are rank-deficient. A direct solve does not always raise an error on such
a matrix. In a set of 400 draws, a direct solve with a fall-back pseudo-inverse accepted one with
$\|HFH-H\|/\|H\|=1.45$, and that draw alone moves the 400-draw aggregate from 1.004
to 1.097, which looks like a rare heavy tail. With an explicit numerical rank (\cref{app:rank}) the
same draws give 1.004, and a further 4,000 draws give 1.003 (400-draw batches
0.999--1.007). There is no heavy tail.
\section{Averaging sketches of one model}
\label{sec:averaging}

Averaging scores over independent projections of one model is not new. \citet[arXiv v1, App.~F.1]{deng2024ensembles}
average TRAK over projections of one MNIST network and find that LDS rises and saturates. For sketched ridge
regression, \citet{patil2024free} analyse ensembles of sketches, whose risk splits into an implicit ridge bias
and a sketching variance. What the damping law adds is the limit. Fix the model and data, and let $S$ be one
query--candidate pair's sketched score as a function of the draw. If $\E|S|<\infty$, an $m$-average of
independent draws converges almost surely to the expected sketched score $\E S$; if also $\E S^2<\infty$, its
variance about $\E S$ is $\mathrm{Var}(S)/m$, so its root-mean-square deviation falls as $1/\sqrt m$. Neither
moment is automatic. With $F=\mathrm{diag}(1,0)$, training gradient $e_1$, query $e_2$, $k=1$ and a Gaussian
sketch $(x,y)^\top$, the zero-ridge score is $-y/x$, which is standard Cauchy, so every finite average of
independent draws has that same law; LoGra's relative ridge only rescales it to $-y/(1.1x)$, which still has no
mean. The cited almost-sure equivalence for one draw does not by itself identify $\E S$: that needs control of
expectations, such as uniform integrability, which holds for bounded gradients in the range of~$F$ when its
smallest nonzero eigenvalue stays away from zero, since every draw's score is then uniformly bounded
(\cref{app:moments}). Given it, for dense sketches $\E S$ is influence at $\mu(k,\lambda)$ to first order, not at the
nominal~$\lambda$. For two-sided sketches $\E S$ is not a ridge in
general, and for Kronecker-product curvature it is approximately the structured damping of
\cref{sec:twosided}. Either way, averaging cannot undo the damping shift. Where the extra
damping costs accuracy, the average converges to something worse than exact influence at the nominal ridge. We
test this on held-out targets, with retraining where we have it. These measurements are of finite averages and
do not rest on the limits.

\subsection{CPU testbeds, with retrained targets}
\label{sec:cpu}

\paragraph{Design.} There are six testbeds: logistic regression and a one-hidden-layer MLP on digits, MNIST
and FashionMNIST (the last two at $14\times14$), with $d$ from 650 to 6,634. Each has 100 models retrained on
random halves of the training set, and $F$ is the exact Gauss--Newton matrix. Each cell uses Gaussian or SJLT-4
sketches at 5, 20 and 60\% of the rank, at LoGra's ridge or $\lambda=0$, with 32 sketches. LDS is
measured on held-out halves of the retraining masks and of the queries; the other halves are used only to choose
a damping oracle (\cref{app:setups}).

\begin{table}[t]
\centering
\small
\caption{Held-out LDS on the CPU testbeds, Gaussian sketches at LoGra's ridge (the SJLT-4 and $\lambda=0$ cells are in the result files to be released). $m$ is the number of averaged sketches. $\bar\lambda$ is the mean of LoGra's per-draw ridge
over the 8 sketches that fit the forecast. Exact influence at $\mu(k,\bar\lambda)$, the dense law's damping on $F$'s
full spectrum, is the dense-law reference evaluated at the fitted mean ridge; it varies with those draws and is not
the average's exact limit. Exact influence at $\bar\lambda$ is the nominal target. The last column compares the
sketch-only forecast of $\mathrm{LDS}(1)/\mathrm{LDS}(24)$ (\cref{sec:forecast}) with the measured value.}
\label{tab:cpu}
\begin{adjustbox}{max width=\linewidth}\begin{tabular}{lrrrrrrr}
\toprule
testbed & $k$/rank & $m=1$ & $m=8$ & $m=24$ & exact IF at $\mu(k,\bar\lambda)$ & exact IF at $\bar\lambda$ & $m=1$ vs 24: forecast / measured \\
\midrule
digits, LR & 5\% & 0.364 & 0.640 & 0.725 & 0.784 & 0.931 & 0.50 / 0.50 \\
digits, LR & 20\% & 0.624 & 0.847 & 0.887 & 0.913 & 0.946 & 0.70 / 0.70 \\
digits, LR & 60\% & 0.813 & 0.923 & 0.937 & 0.945 & 0.895 & 0.87 / 0.87 \\
digits, MLP & 5\% & 0.404 & 0.603 & 0.648 & 0.679 & 0.743 & 0.63 / 0.62 \\
digits, MLP & 20\% & 0.575 & 0.713 & 0.734 & 0.737 & 0.690 & 0.79 / 0.78 \\
digits, MLP & 60\% & 0.593 & 0.643 & 0.646 & 0.650 & 0.612 & 0.91 / 0.92 \\
MNIST, LR & 5\% & 0.293 & 0.491 & 0.546 & 0.590 & 0.750 & 0.53 / 0.54 \\
MNIST, LR & 20\% & 0.512 & 0.688 & 0.721 & 0.746 & 0.799 & 0.70 / 0.71 \\
MNIST, LR & 60\% & 0.679 & 0.777 & 0.791 & 0.798 & 0.777 & 0.86 / 0.86 \\
MNIST, MLP & 5\% & 0.336 & 0.527 & 0.575 & 0.605 & 0.623 & 0.58 / 0.59 \\
MNIST, MLP & 20\% & 0.445 & 0.580 & 0.601 & 0.614 & 0.562 & 0.74 / 0.74 \\
MNIST, MLP & 60\% & 0.460 & 0.513 & 0.520 & 0.522 & 0.485 & 0.88 / 0.88 \\
FashionMNIST, LR & 5\% & 0.375 & 0.509 & 0.536 & 0.561 & 0.707 & 0.69 / 0.70 \\
FashionMNIST, LR & 20\% & 0.583 & 0.710 & 0.732 & 0.753 & 0.809 & 0.79 / 0.80 \\
FashionMNIST, LR & 60\% & 0.728 & 0.811 & 0.824 & 0.831 & 0.834 & 0.88 / 0.88 \\
FashionMNIST, MLP & 5\% & 0.342 & 0.457 & 0.475 & 0.494 & 0.517 & 0.69 / 0.72 \\
FashionMNIST, MLP & 20\% & 0.420 & 0.495 & 0.505 & 0.511 & 0.499 & 0.81 / 0.83 \\
FashionMNIST, MLP & 60\% & 0.430 & 0.464 & 0.469 & 0.473 & 0.461 & 0.91 / 0.92 \\
\bottomrule
\end{tabular}\end{adjustbox}
\end{table}

\paragraph{Results.} Across the 54 cells (\cref{tab:cpu}), 24 sketches raise held-out LDS by
0.04--0.37 over one sketch and reach 91.8--99.7\% of
the LDS of the dense-law reference evaluated at the fitted mean ridge, exact influence at $\mu(k,\bar\lambda)$. In
all 36 cells at LoGra's ridge, the 24-average falls on the same side of exact influence at
the nominal ridge as that reference does. It is above it in 16 cells. In the others the
law's extra damping costs LDS, and the average trails: in every cell at 5\% of the rank, in the logistic
regressions at 20\%, and in FashionMNIST logistic regression at 60\%. These comparisons carry no standard
error, and the closest are small. The 24-average and exact influence at~$\bar\lambda$ are closest for
FashionMNIST, MLP, SJLT-4, 20\% of the rank (0.504 against 0.499). The reference and exact influence
at~$\bar\lambda$ are closest for FashionMNIST, LR, Gaussian, 60\% of the rank (0.831 against 0.834). On
these testbeds, then, averaging moves held-out LDS towards that of the dense-law reference, on whichever side
of the nominal target it lies.

\subsection{A FashionMNIST CNN, with registered readings}
\label{sec:cnn}

\paragraph{Design.} The design and four readings were fixed before the run (\cref{app:setups}). We use a
two-convolution, two-linear CNN with 421,642 parameters, trained on 5,000 FashionMNIST images, with
1,000 test queries. There are 100 models retrained on random halves for LDS (mean query accuracy
0.847) and 5 scoring models. SJLT-4 is applied to the full gradient at $k=1{,}024$ and
$4{,}096$, at LoGra's ridge and $\lambda=0$, with 24 sketches per model and $k$: 8 fit the forecast and 16 are
measured. $S$ is the number of averaged sketches and $M$ the number of scoring models.

\begin{table}[t]
\centering
\small
\caption{FashionMNIST CNN: LDS against the number of averaged sketches $S$ for one scoring model ($M=1$, mean
over the 5 models) and for the average over 5 models ($M=5$). ``Forecast, max gap'' is the largest
$|f_S/f_{16}-\mathrm{LDS}(S)/\mathrm{LDS}(16)|$ over $S=1,2,4,8$; the registered threshold was 0.05.}
\label{tab:cnn}
\begin{adjustbox}{max width=\linewidth}\begin{tabular}{rlrrrrrrrr}
\toprule
& & \multicolumn{5}{c}{one model ($M=1$), $S$ sketches} & \multicolumn{2}{c}{$M=5$} & forecast \\
\cmidrule(lr){3-7}\cmidrule(lr){8-9}
$k$ & $\lambda$ & $S=1$ & 2 & 4 & 8 & 16 & $S=1$ & $S=16$ & max gap \\
\midrule
1,024 & LoGra & 0.183 & 0.209 & 0.230 & 0.244 & 0.254 & 0.279 & 0.340 & 0.093 \\
1,024 & 0 & 0.143 & 0.173 & 0.199 & 0.219 & 0.233 & 0.240 & 0.321 & 0.085 \\
4,096 & LoGra & 0.185 & 0.203 & 0.215 & 0.224 & 0.228 & 0.276 & 0.312 & 0.096 \\
4,096 & 0 & 0.057 & 0.075 & 0.093 & 0.111 & 0.126 & 0.112 & 0.196 & 0.063 \\
\bottomrule
\end{tabular}\end{adjustbox}
\end{table}

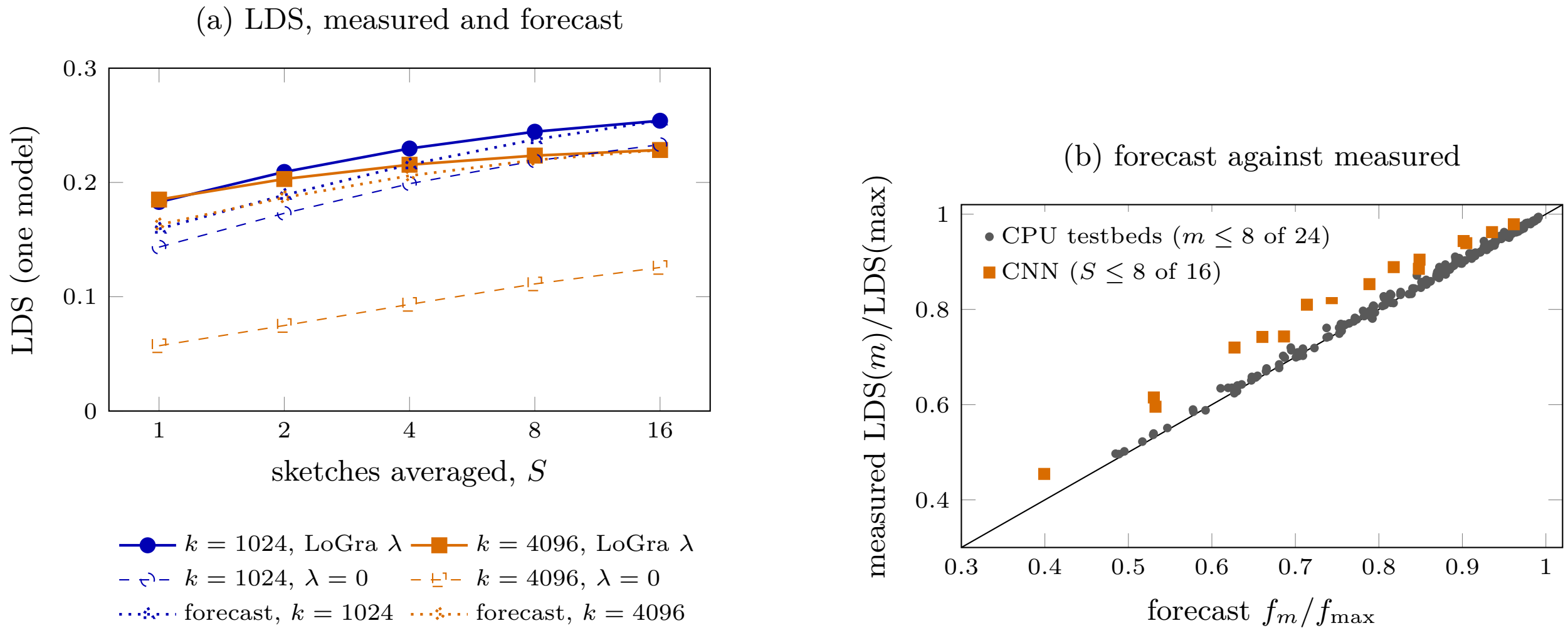
\begin{figure}[t]
\centering
\begin{tikzpicture}
\begin{axis}[width=0.48\linewidth, height=5.2cm, xmode=log, log basis x=2, xtick={1,2,4,8,16},
  xticklabels={1,2,4,8,16}, xlabel={sketches averaged, $S$}, ylabel={LDS (one model)},
  ymin=0, ymax=0.3, legend columns=2, legend style={font=\scriptsize, at={(0.5,-0.32)}, anchor=north,
  draw=none}, legend cell align=left, tick label style={font=\scriptsize},
  label style={font=\small}, title={(a) LDS, measured and forecast}, title style={font=\small}]
\addplot[color=blue!70!black, mark=*, thick] table[x=S, y=k1024logra] {generated/fig_cnn_lds.dat};
\addlegendentry{$k=1024$, LoGra $\lambda$}
\addplot[color=orange!85!black, mark=square*, thick] table[x=S, y=k4096logra] {generated/fig_cnn_lds.dat};
\addlegendentry{$k=4096$, LoGra $\lambda$}
\addplot[color=blue!70!black, mark=o, dashed] table[x=S, y=k1024zero] {generated/fig_cnn_lds.dat};
\addlegendentry{$k=1024$, $\lambda=0$}
\addplot[color=orange!85!black, mark=square, dashed] table[x=S, y=k4096zero] {generated/fig_cnn_lds.dat};
\addlegendentry{$k=4096$, $\lambda=0$}
\addplot[color=blue!70!black, mark=triangle, dotted, thick] table[x=S, y=fc1024] {generated/fig_cnn_lds.dat};
\addlegendentry{forecast, $k=1024$}
\addplot[color=orange!85!black, mark=diamond, dotted, thick] table[x=S, y=fc4096] {generated/fig_cnn_lds.dat};
\addlegendentry{forecast, $k=4096$}
\end{axis}
\end{tikzpicture}\hfill
\begin{tikzpicture}
\begin{axis}[width=0.48\linewidth, height=5.2cm, xmin=0.3, xmax=1.02, ymin=0.3, ymax=1.02,
  xlabel={forecast $f_m/f_{\max}$}, ylabel={measured $\mathrm{LDS}(m)/\mathrm{LDS}(\max)$},
  legend style={font=\scriptsize, at={(0.02,0.98)}, anchor=north west, draw=none}, legend cell align=left,
  tick label style={font=\scriptsize}, label style={font=\small}, title={(b) forecast against measured},
  title style={font=\small}]
\addplot[only marks, mark=*, mark size=1.1pt, color=gray!70!black] table[x=forecast, y=measured]
  {generated/fig_forecast_cpu.dat};
\addlegendentry{CPU testbeds ($m\le8$ of 24)}
\addplot[only marks, mark=square*, mark size=1.6pt, color=orange!85!black] table[x=forecast, y=measured]
  {generated/fig_forecast_cnn.dat};
\addlegendentry{CNN ($S\le8$ of 16)}
\addplot[domain=0.3:1.02, black, thin] {x};
\end{axis}
\end{tikzpicture}
\caption{(a) FashionMNIST CNN: LDS of one scoring model against the number of averaged sketches. The dotted
lines show the sketch-only forecast scaled to the measured $\mathrm{LDS}(16)$. (b) The forecast of the relative
gain against its measured value, on the CPU testbeds (all 216 cases, forecast after centring) and on
the CNN (both $k$ and both ridges, forecast without centring, as registered). Centring moves either forecast by
less than $0.001$. The line is $y=x$.}
\label{fig:averaging}
\end{figure}

\paragraph{Readings.} \Cref{tab:cnn,fig:averaging}(a) give the results.
\begin{enumerate}
\item \emph{Averaging helps at one model (pass at both $k$).} At LoGra's ridge, 16 sketches raise LDS by
+0.071 (95\% interval [+0.068, +0.074], a paired bootstrap over queries,
conditional on the fitted models, retraining masks and realised projections) at $k=1{,}024$ and by
+0.043 ([+0.041, +0.046]) at $k=4{,}096$.
\item \emph{The forecast predicts the gain within 0.05 (fail at both $k$).} The largest gaps are
0.093 and 0.096. The forecast is low at every $S$: at $k=1{,}024$ it gives
0.63 / 0.74 / 0.85 / 0.94 against a measured 0.72 / 0.82 / 0.90 / 0.96 at $S=1,2,4,8$. On this network it
overstates what averaging adds (\cref{sec:forecast}).
\item \emph{Which noise binds (descriptive).} At LoGra's ridge, five models with one sketch each gain more than
16 sketches of one model: +0.096 against +0.071 at $k=1{,}024$, and
+0.091 against +0.043 at $k=4{,}096$. At $\lambda=0$ and
$k=4{,}096$ the order reverses (+0.055 against +0.069). As variances of the raw
predicted margins, the variance between sketches of one model exceeds the variance between models
($2.8$ against $1.2\times10^{-4}$ at $k=1{,}024$;
$6.2$ against $4.5\times10^{-4}$ at $k=4{,}096$). These variances are
not centred across retraining masks: adding one constant to all of a model's subset predictions for one draw
and query changes them but leaves every LDS unchanged. So they do not show which noise limits LDS, and we read only the LDS gains above.
\item \emph{$\lambda=0$ against LoGra's ridge (descriptive).} At $\lambda=0$ LDS is lower at every $S$, most at
$k=4{,}096$ ($82\%$ of the $5{,}000$ training images), where it rises from 0.057 to
0.126 against 0.185 to 0.228 at LoGra's ridge. Averaging
gains more there (+0.069), as expected where zero-ridge noise grows near the rank, but does
not close the gap. Here the extra damping of LoGra's ridge helps.
\end{enumerate}

\subsection{Pythia-14M: fidelity and retrieval against exact influence}
\label{sec:lm}

On the 12 MLP modules of Pythia-14M, with $N=8{,}192$ sequences of 128 tokens in each module's curvature,
64 queries and 512 candidates, we draw 16 independent $64\times64$ Kronecker
sketches per module at LoGra's ridge. Scores are summed over modules, which corresponds to a block-diagonal
inverse curvature. There is no retraining here. The reference is exact block-diagonal influence at each
module's free reading of~$\mu$ (\cref{sec:setting}).
\Cref{tab:lm} shows fidelity and retrieval rising with~$m$. Spearman correlation goes from 0.654 to
0.907. With LoGra's self-influence normalisation, which divides each score by the square root of the training
example's self-influence \citep{choe2024logra}, the overlap
of LogIX's 10 highest-scoring candidates goes from 0.52 to 0.77, and of its 10 lowest from
0.37 to 0.71. The normalisation changes Spearman correlation by at most $0.001$. At every
$m$, the sketches agree better with exact influence at~$\mu$ than at~$\lambda$.

\begin{table}[t]
\centering
\small
\caption{Pythia-14M MLP modules: agreement of an $m$-average of Kronecker sketches with exact block-diagonal
influence; $\mu$ is each module's free reading. Top-10 overlaps use LoGra's normalisation and are labelled by LogIX's sign convention. The forecasts
use draws 0--7 only and are tested on draws 8--15. The fidelity and top-10 columns use all 16 draws, as
$16/m$ disjoint $m$-averages; the measured forecast columns use the 8 test draws, as $8/m$ disjoint
$m$-averages, with 4, 2 and 1 disjoint split-half pairs at $m=1,2,4$ and none at $m=8$.}
\label{tab:lm}
\begin{adjustbox}{max width=\linewidth}\begin{tabular}{rrrrrrr}
\toprule
$m$ & Spearman vs IF($\mu$) & vs IF($\lambda$) & LogIX highest 10 & LogIX lowest 10 & split-half: forecast / measured & $\infty$-average: forecast / measured Pearson vs IF($\mu$) \\
\midrule
1 & 0.654 & 0.637 & 0.52 & 0.37 & 0.525 / 0.521 & 0.723 / 0.710 \\
2 & 0.765 & 0.744 & 0.63 & 0.50 & 0.686 / 0.684 & 0.828 / 0.814 \\
4 & 0.850 & 0.826 & 0.71 & 0.61 & 0.813 / 0.811 & 0.901 / 0.887 \\
8 & 0.907 & 0.881 & 0.77 & 0.71 & -- / -- & 0.947 / 0.932 \\
\bottomrule
\end{tabular}\end{adjustbox}
\end{table}

\subsection{A forecast from the sketches alone}
\label{sec:forecast}

How many sketches are enough? For a query, let $s$ be the across-candidate variance of the infinite-average
score profile and $v$ the between-sketch variance, both estimated from a few fit sketches. Each draw's scores
are first centred across candidates, and the divisor is $n-1$ throughout. The forecast for an $m$-average is
$f_m=\mathrm{mean}_q\sqrt{s/(s+v/m)}$ for the correlation with the infinite average, and $s/(s+v/m)$ for the
split-half correlation. It needs no retraining and no exact influence, and it assumes a finite
between-sketch variance (\cref{app:moments}).

The per-query factor is not new: with $c=v/s$ and $m<M$, its larger-to-smaller ratio $\sqrt{(1+c/m)/(1+c/M)}$
is the multiplier of \citet[\S3.1, Eq.~(10)]{vary2026causal} with $K=m$, $E=M$, which they anchor on a
retraining-based, training-noise-corrected Pearson LDS at $K$ members. We use no anchor: from sketches of one
fixed model we forecast $\mathrm{LDS}(m)/\mathrm{LDS}(M)$ by $f_m/f_M$, per query that multiplier's
reciprocal; on the CNN it fails its registered tolerance (below).

It is an empirical forecast, not a bound. A mean of per-query correlations can exceed it: in a two-dimensional
example every draw correlates perfectly with exact influence while the forecast reads $0.71$, and centring
raises this only to $0.82$ (\cref{app:forecast}). Its record on draws not used to fit it is as follows.
\begin{itemize}
\item \emph{CPU testbeds.} $f_m/f_{24}$ predicts $\mathrm{LDS}(m)/\mathrm{LDS}(24)$ to within 0.026
in all 216 cases (mean absolute error 0.0055). Each cell has 24, 12, 6 and 3 disjoint
groups of test sketches at $m=1,2,4,8$, and a single 24-average as denominator. Centring moves the forecast by at
most 0.0005.
\item \emph{Pythia-14M.} The split-half forecast is within 0.003 at $m=1,2,4$. The forecast
correlation with the infinite average is 0.013--0.014 above the measured
correlation with exact influence at every~$m$.
\item \emph{FashionMNIST CNN.} It fails its registered reading: the largest gaps are 0.093
and 0.096 against a 0.05 threshold. It is low at every $S$, so it overstates the gain
(\cref{fig:averaging}b). The registered reading uses the estimator without centring; centring changes it by
less than $10^{-4}$.
\end{itemize}
\paragraph{A post-hoc diagnosis of the CNN forecast's miss.} This check was made after the run, from the saved
predictions, and does not change the registered result. If each query obeys
$\mathrm{LDS}_q(S)=c_q(S)\,\mathrm{LDS}_q(\infty)$, with $c_q(S)=\sqrt{s_q/(s_q+v_q/S)}$ its forecast, the
measured ratio $\mathrm{LDS}(S)/\mathrm{LDS}(16)$ is a mean of $c_q(S)/c_q(16)$ weighted by each query's own
$\mathrm{LDS}_q(16)$. The registered forecast $f_S/f_{16}$ averages $c_q(S)$ and $c_q(16)$ over queries
without weights, so it is a mean of the same ratios weighted by $c_q(16)$. Recomputed per query from the 8 fit
sketches' predicted margin changes, it is within 0.008 of the registered
forecast and misses by 0.055--0.096. Weighted by
$\mathrm{LDS}_q(16)$, the same per-query forecasts match the measured ratio to within
0.006 in all four arms, and two variants of the weights change this little
(\cref{app:setups}). Shuffling the forecasts across queries while keeping the weights restores a gap of
0.083--0.106. So the agreement depends on which query has which forecast:
queries dominated by sketch noise also tend to have low LDS with that noise removed (Spearman
0.46--0.74 between $c_q(1)$ and $\mathrm{LDS}_q(16)/c_q(16)$). The weights need retrained
targets, so this diagnosis shows an association between a query's sketch noise and its LDS, not a sketch-only
correction; the registered fail stands as the result on prediction from the sketches alone. One sketch-only variant pools $s_q$ and $v_q$ over
queries. Computed from the predicted margin changes, it would have passed the registered reading, which covers
LoGra's ridge only (gaps 0.023 and 0.026), but it misses in the
descriptive $\lambda=0$ arm (0.057 and 0.074). It was found after
this run and would need a fresh registered test.
\section{Related work}
\label{sec:related}

\paragraph{Sketched inverses.} \citet{derezinski2020precise} show that random projections act as implicit
regularisation with $\deff=k$. \citet{lejeune2024sketched} give first- and second-order equivalences for
sketched pseudo-inverses, and their first-order theorem is the one we use. \citet{patil2024free} extend the
first-order equivalence to asymptotically free sketches and analyse sketched ridge ensembles.
\citet{derezinski2020debiasing} use the same $\lambda$--$\mu$ map to debias distributed sketched Newton steps,
and \citet{lejeune2020ols} find ridge-like risk in ensembles of least squares on random feature subsets. Our
contribution is the transfer to attribution scores: the measured trace for two-sided sketches, the aggregate
noise law with its identity, and held-out tests of averaging.

\paragraph{Projection in attribution.} TRAK \citep{park2023trak} projects per-example gradients with a dense
random matrix and averages over models. LoGra \citep{choe2024logra} uses Kronecker-factored projections per
layer, with a relative ridge and self-influence normalisation. TrackStar \citep{chang2024trackstar} uses
two-sided Gaussian projections per block of layers without a ridge term. \citet{hu2026unified} give accuracy
guarantees for random projection of influence functions at an explicit ridge, with sketch sizes governed by the
effective dimension. For Kronecker sketches of Kronecker curvature they give an exactness condition at zero ridge
and factor-wise sketch sizes at a positive ridge. \citet{wang2025taming} show that the ridge and the projection dimension interact, and
select hyperparameters without retraining. \citet[arXiv v1, App.~F.1]{deng2024ensembles} average TRAK over projections
of one model and observe that LDS saturates. Our results suggest where such saturation sits, at the expected
sketched score rather than at influence at~$\lambda$, and that it can sit below exact influence at the nominal
ridge; we have not tested their setup. \citet{vary2026causal} forecast the LDS of larger attribution
ensembles from a retraining-based anchor; our sketch-only forecast uses its reciprocal without it
(\cref{sec:forecast}).

\paragraph{Factored curvature.} K-FAC's factored Tikhonov damping \citep[arXiv version, Sec.~6.3]{martens2015kfac} replaces
$(A\otimes B+\lambda I)$ by a product of damped factors for computational reasons. By \cref{prop:kron}, for
$F=A\otimes B$ a zero-ridge Kronecker sketch has that form to first order where each factor meets the one-sided
theorem's hypotheses, with factor dampings set by the sketch sizes.
\section{Limitations}
\label{sec:limitations}

\begin{itemize}
\item \emph{One checkpoint, one sample.} Each language model was measured at one checkpoint, with one sample of
sequences from one corpus and one projection seed per module. The intervals we report cover projection
randomness. A post-hoc split of one sample measures the sequence-sampling spread at 2,048 and 4,096 sequences
only (the two fail the preset $1/\sqrt N$ check, so we give no spread at 8,192), and shows that a single high-norm
sequence moves $\rho$; an independent, larger corpus sample, not collected, is the remaining check. The trend
across Pythia sizes is descriptive, because the models differ in more than width.
\item \emph{References.} The language-model reference is block-diagonal empirical-gradient influence with
blocks of up to 65,536 coordinates, not a full-model Gauss--Newton matrix and not retraining. Retraining
targets exist only for the CPU testbeds and the CNN.
\item \emph{Scope of the theory.} The noise law is asymptotic, additive, and for dense i.i.d.\ sketches with the
training-gradient Gram as curvature. Everything else, including SJLT, CountSketch, Gauss--Newton curvature,
subsets and two-sided sketches, is empirical. The Kronecker-sum description at positive ridge is an
approximation whose error we measured on synthetic Kronecker-product curvature with diagonal factors and fitted
on a few real blocks; it fails on QKV and MLP-down blocks. The language-model sketches use Gaussian factors, not
LogIX's uniform ones.
\item \emph{The forecast.} It is calibrated on the six CPU testbeds and Pythia-14M's split-half comparison,
and misses its tolerance on the CNN, the one testbed where that tolerance was fixed before the run. The
post-hoc diagnosis of the miss needs the targets; a sketch-only variant found after the run would need a fresh
registered test.
\item \emph{Scale.} Everything ran on one laptop CPU. The CNN is small, and the largest language
model is Pythia-160M. We did not reproduce TRAK's own CIFAR-2 benchmark curve, so none of our results is on
that benchmark.
\end{itemize}

\section{Conclusion}

A random projection in influence-based attribution is not only a source of noise. It shifts the damping. The
measured trace $\rho$, the effective dimension of the projected curvature per sketch coordinate, needs no model;
only under the dense law's mapping is it the share of the damping that the projection supplies. The projection also adds noise whose aggregate over the training set has a closed form at zero ridge for dense
sketches. Averaging sketches of one model removes the noise but not the shift: when the sketched score has a
finite mean, the average converges to it, and for dense sketches, given control of expectations, that mean is
influence at the law's damping to first order. On our CPU testbeds, in all 36
positive-ridge cells, the average landed on the same side of exact influence at the nominal ridge as the
dense-law reference at the fitted mean ridge did. For two-sided sketches we report the measured trace rather than a scalar damping.

\section*{Broader impact}
Training-data attribution scores are used to audit, value and remove training data. We show that a common
sketched estimator computes influence at a larger effective damping than its nominal one. On the two
Pythia-14M layers where we compared exact influence at the nominal and at the read-off damping, at LoGra's
defaults, the ranking change this caused was mild (no draw fell below the registered rank-correlation
threshold of 0.9) and smaller than one projection's noise. On our CPU testbeds with retrained targets, at
small sketch sizes, the same shift lowered held-out LDS by up to 0.16. Which examples were selected also
depended on the projection draw: on the Pythia-14M MLP layers we measured, one sketch's ten highest-scoring
examples overlapped much less with those of exact block-diagonal influence than an average of eight sketches
did. Several draws should therefore be checked before a retrieved example is used to allocate credit or
remove data. Users should report the projection size, the ridge and the number of projections, or the
measured trace, with the scores. The work uses public models and data and involves no human subjects.

\paragraph{Use of AI tools.} AI tools were used to write code, run experiments, and draft text and proofs. The authors reviewed the proofs and take full responsibility for the content.

\appendix
\crefalias{section}{appendix}
\section{Proofs}
\label{app:proofs}

\paragraph{\Cref{prop:noise}(i).} Let $C=P^\top FP$ and $C^+$ either its exact Moore--Penrose inverse or a
symmetric spectral pseudo-inverse with a relative eigenvalue cutoff. In either case $C^+$ and $C$ share an eigenbasis, so $C^+CC^+=C^+$. Hence
$HFH=PC^+(P^\top FP)C^+P^\top=PC^+P^\top=H$. With $F=G^\top G/N$,
$\frac1N\sum_j(g_q^\top(H-R)g_j)^2=g_q^\top(H-R)F(H-R)g_q$ for any~$H$. Expanding and using $HFH=H$ gives the
stated form, which is linear in~$H$.

\paragraph{\Cref{prop:noise}(ii).} Here $H$ uses the exact Moore--Penrose inverse, as the theorem does
(\cref{app:rank} shows why a fixed cutoff will not do). At $\lambda=0$, Theorem~4.1 of
\citet{lejeune2024sketched} states that, under the
listed hypotheses, $\trace[\Psi(H-R)]\to0$ almost surely for every sequence of test matrices $\Psi$ of bounded
trace norm, with $\mu>0$ the solution of $\deff[F](\mu)=k$. Take $\Psi=g_qg_q^\top$ and $\Psi=FRg_qg_q^\top$. Their
trace norms are at most $\|g_q\|^2$ and $\|FR\|\,\|g_q\|^2\le\|g_q\|^2$, since the eigenvalues of
$FR=F(F+\mu I)^{-1}$ lie in $[0,1)$; no bound on $\mu$ is needed. (One holds anyway: with $f_+$ the smallest nonzero
eigenvalue of $F$, each nonzero eigenvalue $f$ gives $f/(f+\mu)\ge f_+/(f_++\mu)$, so $k\ge\rank(F)\,f_+/
(f_++\mu)$ and $\mu\ge f_+(\rank(F)/k-1)$, which the rank condition keeps away from~$0$.)
The two conclusions are $g_q^\top Hg_q-g_q^\top Rg_q\to0$ and $g_q^\top HFRg_q-g_q^\top RFRg_q\to0$. Substituting
into~(i), the error minus $g_q^\top Rg_q-2g_q^\top RFRg_q+g_q^\top RFRg_q=g_q^\top R(I-FR)g_q$ tends to~$0$.
Finally, $I-FR=(F+\mu I-F)R=\mu R$.

\paragraph{The moment convention.} The hypothesis on the sketch requires one entry law for all~$d$. Finiteness
at each~$d$ alone admits the following. Let $k=\lfloor d/3\rfloor$ and let each entry of $\sqrt k\,P$ be $d^2$
or $-d^2$ with probability $d^{-4}/2$ each, and $0$ otherwise. The mean is~$0$, the variance is exactly~$1$, and
every moment is finite at each~$d$, but the $(8+\delta)$-th grows like $d^{12+2\delta}$. The chance that any of
the $dk$ entries is nonzero is at most $dk\,d^{-4}\le d^{-2}/3$, whose sum over $d\ge3$ is at most
0.132. By the Borel--Cantelli lemma, almost surely $P=0$, hence $H=0$, for all large~$d$, and the
aggregate in~(i) is $g_q^\top RFRg_q=g_q^\top Rg_q-\mu\|Rg_q\|^2$ rather than $\mu\|Rg_q\|^2$. A fixed law, such
as the Gaussian of our checks, has the same moments at every~$d$.

\paragraph{\Cref{prop:kron}.} $P^\top FP=(P_o^\top AP_o)\otimes(P_i^\top BP_i)$. The exact Moore--Penrose
inverse of a Kronecker product is the Kronecker product of the factors' Moore--Penrose inverses (a relative
eigenvalue cutoff does not factorise in general), and $(X\otimes Y)(Z\otimes W)=XZ\otimes YW$. The
average over independent $P_o,P_i$ factorises because the expectation of a product of independent factors is
the product of their expectations, entrywise in the Kronecker structure, provided both exist: each entry of the
Kronecker product is a product of one entry from each factor, and a product of independent integrable variables
is integrable. If $A$ is nonsingular, then with $M=A^{1/2}P_o$ the matrix
$A^{1/2}P_o(P_o^\top AP_o)^+P_o^\top A^{1/2}=M(M^\top M)^+M^\top$ is an orthogonal projector, so
$0\preceq P_o(P_o^\top AP_o)^+P_o^\top\preceq A^{-1}$ and every entry of the factor is bounded.

\paragraph{The factor-wise reading.} Let $H_o=P_o(P_o^\top AP_o)^+P_o^\top$. The shifted-inverse reading of
$H_o$ applies the one-sided theorem to that factor along a sequence, with the hypotheses of
\cref{prop:noise}(ii) for it: the entries of $\sqrt{k_o}\,P_o$ i.i.d.\ from one law, the same along the
sequence, with mean~$0$, variance~$1$ and finite $(8+\delta)$-th moment, independent of~$A$; $\|A\|$ bounded, the smallest nonzero eigenvalue of $A$ bounded away
from zero, $0<\liminf k_o/d_o\le\limsup k_o/d_o<\infty$, and $\limsup k_o/d_o<\liminf\rank(A)/d_o$; the
expectation then needs the control of \cref{app:moments}. The rank condition can fail for one factor and not
the other. For a Gaussian $P_o$ with $k_o\ge\rank(A)$, $P_o^\top AP_o$ almost
surely has the rank of $A$, so with $M=A^{1/2}P_o$ the projector $M(M^\top M)^+M^\top$ is onto the range of~$A$,
and $AH_oA=A^{1/2}M(M^\top M)^+M^\top A^{1/2}=A$. Meanwhile $\deff[A](\alpha)=\sum_ja_j/(a_j+\alpha)\le\rank(A)$
for $\alpha\ge0$, with equality only at $\alpha=0$, so a positive factor damping solving
$\deff[A](\alpha_0)=k_o$ exists only when $k_o<\rank(A)$, and none exists when $k_o>\rank(A)$. With
$A=\mathrm{diag}(3,2,1,0,0,0)$, $B=\mathrm{diag}(1,0.5,0.25,0.1)$, $k_o=4$ and $k_i=2$, the per-draw
factorisation and $AH_oA=A$ hold to rounding error in each of 20 Gaussian draws.

\section{The forecast is not a bound}
\label{app:forecast}

Let $g_i=(t_i,1)$ for candidates $i=1,\dots,n$, with the $t_i$ distinct, of mean~$0$ and variance~$1$ (divisor
$n$) across candidates, so $F=\frac1n\sum_ig_ig_i^\top=I_2$. Take the query $g_q=e_1$, a single Gaussian coordinate ($k=1$) and $\lambda=0$. Then $H$ is
the projector onto a uniformly random direction $(\cos\theta,\sin\theta)$, and the score profile of one draw is
$S_i=\cos^2\theta\,t_i+\sin\theta\cos\theta$. Every draw, and every finite average of draws, has Pearson and
Spearman correlation~$1$ with the exact profile~$t$. The infinite average is $t/2$, so $s=1/4$. The mean
between-sketch variance is $v=\mathrm{Var}(\cos^2\theta)+\mathrm{Var}(\sin\theta\cos\theta)=1/8+1/8=1/4$, so
$f_1=\sqrt{s/(s+v)}=1/\sqrt2\approx0.707$. Centring each draw across candidates removes the offset
$\sin\theta\cos\theta$, giving $v=1/8$ and $f_1=\sqrt{2/3}\approx0.816$. It cannot remove the random positive
scale $\cos^2\theta$, to which correlation is invariant. A ratio of second moments and a mean of per-draw
correlations are different estimands, so we claim no inequality between them.

\section{The Kronecker-sum family}
\label{app:kron}

For $F=A\otimes B$ with diagonal factors $A=\mathrm{diag}(a)$ and $B=\mathrm{diag}(b)$ of size~$n$, every
Kronecker sketch average is diagonal, with weights $w_{ij}$ and precisions $p_{ij}=1/w_{ij}$. A family member
$(A\otimes B+\alpha I\otimes B+\beta A\otimes I+\delta I)^{-1}$ has precision
$p_{ij}=(a_i+\alpha)(b_j+\beta)+\delta-\alpha\beta$, so its rectangular difference
$p_{11}-p_{1n}-p_{n1}+p_{nn}=(a_1-a_n)(b_1-b_n)$ does not depend on the parameters. A member scaled by
$\gamma>0$ has every rectangular difference equal to $\gamma(a_i-a_{i'})(b_j-b_{j'})$. Since attribution
rankings ignore a common scale, membership up to scale is the relevant question.

\paragraph{A $2\times2$ example.} Take $A=B=\mathrm{diag}(4,1)$, one Gaussian coordinate per side, and the relative
ridge $\lambda=0.1\,P^\top FP$. Then $H=\bigl(uu^\top/(u^\top Au)\bigr)\otimes\bigl(vv^\top/(v^\top Bv)\bigr)/1.1$
with $u,v$ uniform directions. Since $\E[1/(4\cos^2\theta+\sin^2\theta)]=1/2$ for a uniform angle,
$\E[uu^\top/(u^\top Au)]=\mathrm{diag}(1/6,1/3)$. The precision of the mean is $1.1\cdot\mathrm{diag}(36,18,18,9)$, with
rectangular difference $9.9$, while every unscaled family member has $(4-1)^2=9$. This example shows only the
scale: the mean is exactly $1.1^{-1}[(A+2I)\otimes(B+2I)]^{-1}$, a scaled member with $\alpha=\beta=2$,
$\delta=4$, because with one coordinate per side LoGra's relative ridge only rescales. With four parameters, a scaled member
matches any $2\times2$ diagonal precision whose rectangular difference has the sign of $(a_1-a_2)(b_1-b_2)$. Membership up to scale needs a larger example.

\paragraph{A $3\times2$ example outside the family, even up to scale.} With one Gaussian coordinate per side and
diagonal $A$ and $B$, the mean is $1.1^{-1}\,\mathrm{diag}\bigl(1/h_a(a_i)\bigr)\otimes\mathrm{diag}\bigl(1/h_b(b_j)\bigr)$,
where, writing $\E[u_i^2/(u^\top Au)]=\int_0^\infty\E[u_i^2e^{-tu^\top Au}]\,dt$ for a standard Gaussian~$u$,
\[
h_a(x)=\Bigl[\int_0^\infty\frac{D_a(t)}{1+2tx}\,dt\Bigr]^{-1},\qquad D_a(t)=\prod_j(1+2ta_j)^{-1/2}.
\]
The ratio of the mean's rectangular difference to the family's is then
$1.1\,[h_a(a_i)-h_a(a_{i'})][h_b(b_j)-h_b(b_{j'})]/[(a_i-a_{i'})(b_j-b_{j'})]$. Differentiating $1/h_a$ under the
integral and applying the Cauchy--Schwarz inequality shows that $h_a$ is increasing and strictly concave, so its
slopes on consecutive intervals differ. With three distinct positive $a_j$ and two distinct $b_j$, the two
rectangles on consecutive $a$-pairs therefore have different ratios, and no single scale fits. For $A=\mathrm{diag}(1,2,3)$ and
$B=\mathrm{diag}(1,2)$, quadrature gives ratios 1.45934 and 1.21587 for the rectangles on $a$-pairs
$(1,2)$ and $(2,3)$; a Monte Carlo check of $h_a$ and $h_b$ with $2\times10^6$ draws agrees to within
0.11\%, and
the same code returns $h=6$ and $3$ for the $2\times2$ example above. The simulated control below measures the size of
the departure in a larger setting.

\paragraph{Measured.} With $a_j=b_j=1/j$, Gaussian factor sketches of $s=n/4$ coordinates per factor, and
LoGra's per-draw ridge, the excess of the corner rectangular difference over the unscaled family's value is
7.1\% (s.e.\ 0.12 points), 2.3\% and
0.6\% at $n=32$, $64$ and $128$. At $n=32$ the fixed and zero ridge give
7.2\% and 7.1\%. Up to scale, membership requires the ratio of
the measured to the family's rectangular difference to be the same constant~$\gamma$ for every rectangle. Across
rectangles anchored at the first corner it varies at $n=32$ from 1.047 to
1.069 (5--95\%; minimum 1.030), with a standard error of about
0.001, so no rescaled member fits; at $n=64$ and $128$ the spread is
1.014--1.022 and 1.004--1.007. Most of
the excess is a common scale; the part that rescaling cannot absorb is about 2\% at $n=32$ and shrinks with~$n$.

\section{Numerical rank and the exact inverse}
\label{app:rank}

The theory (\cref{prop:noise,prop:kron}) uses the exact Moore--Penrose inverse. Computation replaces it by the
symmetric spectral pseudo-inverse of $C=P^\top FP$: eigenvalues at or below a fixed multiple of the largest are
treated as zero, and the numerical rank is recorded for each draw. The multiple is $10^{-12}$ in the package
routine and in every study that uses it or the same rule: the CPU testbeds, the sketch-noise checks of
\cref{sec:noise}, the digits replay and tail checks below, the CNN's zero-ridge arm and, per factor, the
synthetic Kronecker controls.
The Pythia-14M breakdown map and its follow-up checks use $10^{-11}$ (its exact zero-ridge reference uses
$10^{-12}$ on the Gram's eigenvalues). The other language-model studies (the trace runs, the registered
comparison, the retrieval study and the whole-model run) use positive ridges only and solve $C+\lambda I$
directly; the zero-ridge statistic $k/\trace C^{-1}$ of the trace runs is reported only when $C$ has full
numerical rank at $10^{-12}$. Synthetic checks with Gaussian factors, where the projected matrix is almost
surely nonsingular, solve zero-ridge systems directly; one is the $F=I$ Kronecker reading in the caption of
\cref{tab:trace}.

\paragraph{Why the theory needs the exact inverse.} A fixed relative cutoff can discard positive directions at
every size. Take $F=\mathrm{diag}(1,\epsilon,\dots,\epsilon)\in\R^{d\times d}$ with $\epsilon=10^{-14}$, $k=d/4$,
a Gaussian sketch and the query $e_2$. This $F$ has full rank and smallest eigenvalue $\epsilon$ at every~$d$.
The root of $\deff[F](\mu)=k$ tends to $3\epsilon$. The projected matrix is a rank-one spike with eigenvalue near
one plus a bulk of eigenvalues at most $\epsilon\|P\|^2$, about $9\epsilon$. A cutoff of $10^{-12}$ keeps only
the spike, whose direction has vanishing overlap with~$e_2$, and the ratio of the aggregate squared error to
$\mu\|Rg_q\|^2$ is then close to $\epsilon/\mu$, which tends to $1/3$. With the package routine, one draw each at
$d=100$, $400$ and $1{,}200$ keeps rank one and gives 0.3200, 0.3300 and 0.3322.
With the exact inverse, computed stably as a rank-one update around the bulk, the ratio over 20
further draws has mean 0.967, 1.004 and 1.003 (standard deviation
0.135, 0.094 and 0.045), as \cref{prop:noise}(ii) predicts.
The cutoff is a numerical choice for the experiments, justified by the replay below, not part of the theory.

\paragraph{Why a cutoff rather than a direct solve.} A direct
solve with a fall-back pseudo-inverse only when it raises is not safe for sparse sketches. Exactly singular
projected matrices occur with positive probability, and a direct solve can return a finite, wrong answer. On
digits with SJLT-4 at $k=324$, 66 of a set of 400 draws are rank-deficient,
and 1 of them passed a direct solve with $\|HFH-H\|/\|H\|=1.45$. That single
draw moves the 400-draw aggregate from 1.004 (rank rule) to 1.097 (direct solve). Its rank
is $323$ at every cutoff from $10^{-14}$ to $10^{-8}$. On a further 4,000 draws,
14\% are rank-deficient (minimum rank 321). The rank rule gives
1.003; the direct solve with fall-back gives 1.007, with one 400-draw batch at
1.036, because 4 rank-deficient draws pass it. On the CNN all zero-ridge
projected matrices have full numerical rank, and the two solves give the same LDS predictions to within
$10^{-9}$ relative.

\section{Moments of the sketched score}
\label{app:moments}

Fix $F$, $g_q$, $g_i$ and the ridge rule (a fixed $\lambda\ge0$, or LoGra's, which sets $\lambda$ from each
draw), and let $S=-g_q^\top Hg_i$ for a random sketch~$P$. If
$\E|S|<\infty$, the strong law of large numbers makes the average of $m$ independent copies converge almost
surely to $\E S$; if $\E S^2<\infty$, that average has variance $\mathrm{Var}(S)/m$.

\paragraph{A score without a mean.} Take $F=\mathrm{diag}(1,0)$, $g_i=e_1$, $g_q=e_2$, $k=1$ and $P=(x,y)^\top$
with $x,y$ independent standard Gaussians. At $\lambda=0$, $H=PP^\top/x^2$ and $S=-y/x$, a standard Cauchy
variable. An average of $m$ independent copies is again standard Cauchy, so it never settles: over
4{,}000 replicates its interquartile range is 1.95--2.10 at
$m=1$, $10$, $100$ and $1{,}000$, against 2 for the Cauchy law. LoGra's ridge, here $\lambda=0.1x^2$, gives
$S=-y/(1.1x)$, still Cauchy (1.80--1.87, against $2/1.1$). The
query lies outside the range of~$F$.

\paragraph{A bound inside the range.} If $g_q=F^{1/2}u_q$ and $g_i=F^{1/2}u_i$, then with $M=F^{1/2}P$,
$F^{1/2}HF^{1/2}=M(M^\top M+\lambda I)^+M^\top$ has eigenvalues in $[0,1]$ for every sketch, every $\lambda\ge0$
and either inverse, so $|S|\le\|u_q\|\,\|u_i\|$ and all moments exist. On a rank-25 $F$ in $\R^{40}$ with $k=10$,
the largest ratio of $|S|$ to this bound over 2{,}000 Gaussian draws is 0.354 at zero ridge and
0.327 at LoGra's. Training gradients lie in the range of $F$ when $F$ is their Gram; held-out
queries in general do not, so we do not verify the moment conditions in our experiments. The finite averages
we measure do not need them.

\paragraph{From one draw to the expectation.} The first-order equivalence of \citet{lejeune2024sketched} holds
almost surely for one draw as the dimensions grow. Reading $\E S$ as influence at~$\mu$ needs it for the
expectation, which takes uniform integrability of the scores along the sequence, or a result that covers the
expectation directly; the theorem gives neither. Under the bound above it holds: with the smallest nonzero
eigenvalue $f_+$ of $F$ bounded away from zero, as \cref{prop:noise}(ii) assumes, $\|u\|\le\|g\|/\sqrt{f_+}$, so
for bounded gradients in the range of $F$ dominated convergence passes the limit to the expectation. For a
Kronecker sketch of nonsingular factors, each factor operator lies between 0 and the factor's inverse
(\cref{app:proofs}), so the factor expectations exist, and the same argument applies to each factor when its
smallest eigenvalue stays away from zero. With a singular factor an entry can lack a mean: for
$A=\mathrm{diag}(1,0)$ and one coordinate, the off-diagonal entry of $P_o(P_o^\top AP_o)^+P_o^\top$ is the
Cauchy variable $y/x$.

\section{Experimental details}
\label{app:setups}

\paragraph{CPU testbeds.} Digits logistic regression ($d=650$) and MLP ($d=2{,}410$), and MNIST and FashionMNIST
at $14\times14$ with both models ($d=1{,}970$ and $6{,}634$). Each has 100 models retrained on random halves of
the training set. $F$ is the exact Gauss--Newton matrix at the full-data optimum. Each cell has 32 sketches:
8 fit the forecast, and 24 are measured in disjoint groups. LDS uses the held-out half of the retraining masks and
of the queries. The other halves only choose a damping oracle that the comparisons do not use.
The models are multinomial logistic regression (L2 penalty $10^{-2}$ on digits and $10^{-3}$ on MNIST and
FashionMNIST; convex, so retraining is exact, warm-started from the full fit) and a one-hidden-layer tanh MLP
with 32 units (weight decay $10^{-3}$, full-batch L-BFGS in float64 from a fixed initialisation). They are trained
on 1,000 (digits) or 2,000 (MNIST, FashionMNIST) training points, with 150--200 test queries. Scores use the
gradients of the test margin $\log p_y-\log(1-p_y)$ and of the per-example training losses. $F$ is the
Gauss--Newton matrix of the mean training loss, without the regulariser.

\paragraph{FashionMNIST CNN.} The CNN has two convolutional and two linear layers, 421,642 parameters. It is
trained with SGD and Nesterov momentum 0.9, learning rate 0.05 decayed linearly to 0, weight decay
$5\times10^{-4}$, batch 128, for 20 epochs, without augmentation. Training uses $n=5{,}000$ images drawn from the
training set and 1,000 test queries (fixed seed). There are 5 scoring models on all $n$ images and 100 LDS models,
one per random half. Scores use TRAK's estimator (\cref{sec:setting}) with SJLT-4 on the full margin gradient at $k=1{,}024$ and $4{,}096$, at $\lambda=0$ and
LoGra's rule, with 8 fit and 16 test sketches per model and~$k$. The readings, fixed before the run, were:
(1) averaging helps at one model if $\mathrm{LDS}(16)-\mathrm{LDS}(1)$ has a 95\% interval above~0 at
both~$k$, from 1{,}000 bootstrap resamples of the test queries, paired across conditions (so the interval is
conditional on the fitted models, retraining masks and realised projections); (2) the forecast passes if the measured $\mathrm{LDS}(S)/\mathrm{LDS}(16)$ is within 0.05 of
$f_S/f_{16}$ for $S=1,2,4,8$; (3) which noise binds, descriptive; (4) $\lambda=0$ against LoGra's ridge,
descriptive. No pass or fail criterion was changed after the run. The interpretation of reading~(3) was later narrowed: its variances are of uncentred predictions and do not show which noise limits LDS.
In the post-hoc diagnosis (\cref{sec:forecast}), setting the negative weights to zero, for the
11--24\% of queries with $\mathrm{LDS}_q(16)<0$, gives a largest gap of
0.016, and weights from the fit sketches' own LDS give 0.006. The Spearman
correlations between $c_q(1)$ and $\mathrm{LDS}_q(16)/c_q(16)$ leave out at most 229 of 5{,}000 query--model pairs whose estimated signal is not
positive. Pearson in place of Spearman LDS moves the measured ratio by at most 0.003.

\paragraph{Pythia.} Models from the Pythia suite \citep{biderman2023pythia} (14M, 70M, 160M), sequences of 128
tokens from a 10,000-document sample of the Pile \citep{gao2020pile}. Per module, the curvature is the Gram of
per-sequence gradients. A $64\times64$ Kronecker projection with Gaussian factors (LoGra's sizes) is used per
linear module, with $\lambda=0.1\times$ the mean projected eigenvalue.

\paragraph{Sequence-sampling spread (post hoc).} Pythia-70M's run of 8{,}192 sequences, with the stored
$64\times64$ Kronecker projection of each of its 24 modules. The statistic is the median over modules of $\rho$,
with LoGra's ridge recomputed on each subset. Each of 20 random partitions splits the
sequences into four disjoint quarters, and pairs of quarters give two halves. Conditional on the one sample,
the two halves of a partition are complements, and all partitions reuse that sample, so their range is not a
confidence interval. Per partition, with
$T_a$ and $T_b$ the statistic on the two halves, the spread at 4{,}096 is $|T_a-T_b|/\sqrt2$ and at 2{,}048 the standard deviation of the four
quarters; both are pooled by root mean square. The design, fixed before the run, extrapolates to 8{,}192 by
$1/\sqrt N$ only if the ratio of the two spreads lies within 30\% of $\sqrt2$, that is in
1.09--1.84; it was 0.50. Repeated draws of the corpus sample
were not used: the 8{,}192 sequences are first chunks of distinct documents, and only 8{,}843 of the 10{,}000
documents are long enough, so any two draws would share about 93\% of their documents. The runs with more
sequences keep the first 8{,}192 and, beyond 8{,}843, add later 128-token chunks of documents already in the
set, so the 16{,}384 and 32{,}768-sequence samples have 8{,}843 distinct documents.

\paragraph{The breakdown map.} Pythia-14M, 2,048 sequences of 128 tokens, which make $F$ of rank 2,048; the first
512 are scored and 64 more are queries. The modules are layer 2's attention output ($d=16{,}384$), layer 2's MLP
down-projection ($d=65{,}536$) and the input embedding ($d\approx6.4$M, mostly dead coordinates). Sketch sizes
are $k=64$ to $4{,}096$ ($1/32$ to twice the rank), with 16 sketches per cell. For each cell, $\mu_{\mathrm{fit}}$ is
the damping whose exact influence best matches the 16-average (per-query Pearson correlation, log grid with
refinement). \emph{Ridge-likeness} is the correlation of the average with $\IF(\mu_{\mathrm{fit}})$ divided by
the average's split-half ceiling, so 1 means a ridge within noise. Statuses, fixed before the run:
\emph{unstable} if the ceiling is below 0.5; \emph{not ridge} if ridge-likeness is below 0.95; \emph{biased} if
$\mu_{\mathrm{fit}}/\mu(k,\lambda)$ or the fitted scale is outside $[0.8,1.25]$; \emph{holds} otherwise.

\paragraph{Registered comparison on two exact layers.} Pythia-14M, layer 2's attention output
($d=16{,}384$) and MLP down-projection ($d=65{,}536$). The curvature is the Gram of $N=8{,}192$ per-sequence
gradients, and exact influence at any damping is computed through the $N\times N$ Gram. 64
queries are scored against 512 training sequences. The sketches are SJLT at
$k=256,1{,}024,4{,}096$ and Kronecker at $16\times16$, $32\times32$ and $64\times64$, with 8 draws $e$
each at LoGra's ridge $\lambda_e$ (computed per draw). Each draw's read-off is $\hat\mu_e=\lambda_e/(1-\hat\rho_e)$.
The registered comparison takes the mean of the 8 sketched score matrices. It
compares that mean with the mean of the exact score matrices at the $\lambda_e$ and with the mean at the
$\hat\mu_e$, by mean per-query Spearman correlation. An earlier analysis had instead averaged $\lambda$ over the
draws and evaluated exact influence at that $\bar\lambda$ and at the dense law's $\mu(\bar\lambda)$, solved on $F$'s
full spectrum. Against the nominal ridges the two analyses agree to three decimals in every row. The second
targets differ: for SJLT the read-off and the law's $\mu$ agree closely, within 0.4\% in
every draw (at worst 9.221$\lambda$ against 9.257$\lambda$, on the attention
output), while for Kronecker sketches the read-off is smaller (for example $1.79$ against $2.20\times\lambda$ at $64\times64$ on the MLP down-projection). The
correlations move by at most 0.013, and the same 10 of 12 rows favour the larger damping.

\section{Reproducibility}
\label{app:repro}

The tables, the figures and most numbers in the text are generated from the result files by a
single script; the remaining numbers are transcribed from the experiment reports. Inputs (model weights,
tokenizers, the corpus sample and the image datasets) are recorded with their sizes and SHA-256 hashes, except
the digits data, which ships with scikit-learn. Everything ran on a single laptop CPU, typically with two
threads. We will release the code and the result files.

\end{document}